\documentclass{article}

\usepackage[final]{neurips_2023}

\usepackage[utf8]{inputenc} 
\usepackage[T1]{fontenc}    
\usepackage{hyperref}       
\usepackage{url}            
\usepackage{booktabs}       
\usepackage{amsfonts}       
\usepackage[ruled,vlined,linesnumbered]{algorithm2e}     
\DontPrintSemicolon
\usepackage{amsmath}        
\usepackage{nicefrac}       
\usepackage{microtype}      
\usepackage{xcolor}         
\usepackage{graphicx}

\title{PHI-DQN: Progressive-Horizon In-Context Fitted Q-Iteration for Deep Q-Network}

\author{
  Junghun Lee \\
  \texttt{junghun.lee@kaist.ac.kr}
  \And
  Minseo Kim \\
  \texttt{icystar@kaist.ac.kr}
  \And
  Yujeong Han \\
  \texttt{evlingbling@kaist.ac.kr}
}

\begin{document}

\maketitle

\begin{abstract}
Deep Q-Networks (DQN) can be sample-inefficient during early training, while TabPFN-based in-context fitted Q-iteration (FQI) faces limitations in extending its reward horizon.
We propose PHI-DQN, a teacher–student framework that integrates in-context FQI into DQN training.
PHI-DQN progressively extends the teacher's effective reward horizon through warm starts and employs value clipping and large-margin loss to mitigate estimation errors.
An adaptive gate further reduces reliance on unreliable teacher guidance.
Experiments demonstrate improved learning performance over DQN and ICR-RL on CartPole and Acrobot, while adaptive guidance mitigates performance degradation on LunarLander.
\end{abstract}

\section{Introduction}
\label{sec:intro}

Deep Q-Networks (DQN) approximate action-value functions using neural networks but often require substantial interaction to learn effective policies.
Recent advances in tabular foundation models offer an alternative approach to value estimation. TabPFN~\citep{hollmann2022tabpfn,hollmann2025accurate} performs in-context prediction from limited labeled data without task-specific gradient updates.
ICR-RL~\citep{schiff2026icr} leverages TabPFN to estimate Q-functions through fitted Q-iteration (FQI), while TabQL~\citep{liu2026tabql} uses Q-value estimates from a trained DQN as context labels for TabPFN-based action selection.

However, these approaches have several limitations.
ICR-RL relies entirely on in-context inference, and extending its reward horizon requires additional Bellman backups within each FQI run, incurring substantial computational cost.
TabQL, in contrast, may inherit errors and biases from the DQN-generated Q-value labels.

To address these limitations, we propose PHI-DQN, a teacher–student framework in which DQN learns through standard TD updates with auxiliary guidance from TabPFN-based in-context FQI.
A warm-start mechanism progressively extends the teacher's effective reward horizon across successive FQI runs without increasing the per-run backup budget.
To mitigate estimation errors, we employ value clipping and a large-margin loss that transfers the teacher's action preferences rather than its absolute Q-values.
We further introduce an adaptive gate that reduces teacher influence when the student outperforms the teacher.

Experiments show that PHI-DQN improves learning performance over DQN and ICR-RL on CartPole and Acrobot.
Ablation studies demonstrate the effectiveness of margin-based transfer over direct Q-value regression, while adaptive guidance mitigates performance degradation on the more challenging LunarLander task.

Our main contributions are summarized as follows:
\begin{itemize}
    \item \textbf{Progressive-horizon in-context FQI.}
    We use warm starts to progressively extend the effective
    reward horizon across FQI runs without increasing the
    per-run backup budget.

    \item \textbf{Robust teacher--student knowledge transfer.}
    We combine value clipping and large-margin loss to mitigate
    teacher errors and transfer action preferences rather than
    absolute Q-values.

    \item \textbf{Empirical evaluation.}
    We evaluate PHI-DQN across environments of varying complexity,
    demonstrating gains in sample efficiency and revealing
    limitations of teacher guidance.
\end{itemize}

\section{Preliminaries}
\label{sec:prelim}
\paragraph{Deep Q-Network.}
DQN \citep{mnih2015human} approximates the optimal action-value function with a neural network $Q_\theta$. It collects transitions using an $\epsilon$-greedy policy and trains on minibatches sampled from a replay buffer. For each transition $(s_i,a_i,r_i,s'_i)$, DQN updates $Q_\theta(s_i,a_i)$ toward the target $r_i+\gamma\max_{a'}Q_{\theta^-}(s'_i,a')$, where $Q_{\theta^-}$ is a periodically updated target network. We take the continuation value to be zero at terminal states.

\paragraph{Fitted Q-iteration.}
Fitted Q-iteration (FQI)\citep{ernst2005tree}  solves the same fixed point on a fixed set of transitions by repeated regression. Starting from an initial estimate $Q^(0)$, iteration $k$ relabels every transition with a Bellman target and fits a new regressor to these labels:

\begin{equation}
    y^{(k)}_i = r_i + \gamma \max_{a'} Q^{(k-1)}(s'_i, a'), \qquad Q^{(k)} = \mathrm{fit}\big(\{((s_i, a_i),\, y^{(k)}_i)\}_i\big), \qquad k = 1, \dots, K
\end{equation}

Each backup extends the lookahead by one step. When $Q^{(0)}$ is fitted to immediate rewards, $K$ backups yield a nominal horizon of $K+1$ reward terms.


\paragraph{In-context regression.}
TabPFN \citep{hollmann2025accurate} is a pretrained transformer that predicts a target for a query input by conditioning on labeled examples, without updating its parameters. In FQI, each input is a state-action pair, $(s_i,a_i)$ and its label is the current Bellman target $y_i^{(k)}$. Replacing these labels after each backup gives a new Q-function estimate using the same pretrained model.

\section{Related Work}
\label{sec:related}
\paragraph{In-context learning for reinforcement learning.}
ICR-RL \citep{schiff2026icr} uses TabPFN for both fitted Q-iteration and action selection. Each refit starts with observed rewards as context labels and updates them through Bellman backups. The agent then uses the resulting Q-values to select actions. TabQL \citep{liu2026tabql} obtains its labels from a DQN trained during a warm-up phase. After warm-up, the DQN supplies Q-value labels for new transitions, while TabPFN uses the labeled context to select actions. In PHI-DQN, the DQN selects actions throughout training and learns through TD updates. TabPFN serves as a teacher: it carries its Q-function estimate across refits and provides a preferred action for the student's auxiliary margin loss.


\section{Proposed Method}
\label{sec:method}
We propose PHI-DQN, which integrates TabPFN-based in-context fitted Q-iteration (FQI) into DQN training through a teacher–student framework.
DQN acts as the student, interacting with the environment, storing transitions in its replay buffer, and learning through standard TD updates.
TabPFN acts as the teacher, periodically estimating Q-values from the replay buffer and providing auxiliary guidance to the student.
Algorithm 1 summarizes the overall procedure.

\begin{algorithm}[t]
\caption{Progressive-Horizon In-Context DQN (PHI-DQN)}
\label{alg:phi_dqn}

\KwIn{Environment $\mathcal E$, budget $T$, discount factor $\gamma$,
refit interval $P$, backup steps $K$, context size $N$,
margin $m$, teacher weight $g$}
\KwOut{Student Q-network $Q_\theta$}

Initialize student $Q_\theta$, target network $Q_{\theta^-}$,
and replay buffer $\mathcal B$\;

\For{$t=1,\ldots,T$}{
    Collect transition $(s,a,r,s')$ using the
    $\epsilon$-greedy policy of $Q_\theta$ and store it in $\mathcal B$\;
    Update $Q_\theta$ by minimizing
    $\mathcal L_{\mathrm{TD}}(\theta)
    +g\mathcal L_{\mathrm{margin}}(\theta)$\;
    Periodically update target network $Q_{\theta^-}$\;

    \If{$t\bmod P=0$}{
        Sample context $C$ of size $N$ from $\mathcal B$\;

        \If{first teacher refit}{
            Initialize $Q_T$ by fitting TabPFN on
            $\{((s_i,a_i),r_i)\}_{i\in C}$\;
        }

        \For{$k=1,\ldots,K$}{
            Compute Bellman targets $y_i=r_i+\gamma\max_{a'}Q_T(s'_i,a')$\;
            Clip targets to the feasible discounted-return range\;
            Update $Q_T$ by fitting TabPFN on
            $\{((s_i,a_i),y_i)\}_{i\in C}$\;
        }
    }
}
\Return{$Q_\theta$}\;
\end{algorithm}

\subsection{Progressive-horizon in-context FQI}
In-context FQI estimates Q-values through iterative Bellman backups.
However, starting each run from scratch and performing only $K$ backups limits the reward horizon captured by the teacher.
Increasing $K$ is computationally expensive, as each backup requires an additional TabPFN inference.

To address this limitation, PHI-DQN reuses the previous run's final Q-function estimate to initialize each subsequent run.
Specifically, every $P$ environment steps, the teacher samples a context $C_n$ from the student's replay buffer and performs $K$ Bellman backups, starting from the previous estimate.
Thus, each run adds $K$ backups to the cumulative total, reaching $nK$ backups after $n$ runs.
This allows information from progressively longer reward horizons to influence the teacher's estimates without increasing the per-run backup budget.
Formally, the teacher's initialization and Bellman backup updates are defined as follows.

\begin{equation}
\begin{aligned}
Q^{(n,0)}_T &= \begin{cases} \mathrm{TabPFN}\big(\cdot \mid \{((s_i,a_i),\, r_i)\}_{i \in C_1}\big) & n = 1 \\ Q^{(n-1,K)}_T & n > 1 \end{cases} \\
y^{(n,k)}_i &= r_i + \gamma \max_{a'} Q^{(n,k-1)}_T(s'_i, a') \\
Q^{(n,k)}_T &= \mathrm{TabPFN}\big(\cdot \mid \{((s_i,a_i),\, y^{(n,k)}_i)\}_{i \in C_n}\big), \qquad k = 1, \dots, K
\end{aligned}
\end{equation}

The incremental variant of NFQ~\citep{riedmiller2005neural} also continues FQI as new transitions are collected, retaining the previously trained neural network and fitting it on the expanded dataset.
Its primary motivation, however, is to acquire useful training data through the current greedy policy, rather than to study or explicitly extend the effective Bellman backup horizon.


\subsection{Bounding Teacher Targets with Value Clipping}
While warm starting extends the effective reward horizon across runs, it also introduces a risk of error accumulation. In particular, estimation errors in the teacher's Q-values can accumulate and grow with repeated Bellman backups, potentially leading to increasingly inaccurate estimates.

At each iteration, we clip the Bellman targets $y_i^{(n,k)}$ to the feasible discounted-return range:
\[
\left[
\frac{\min(r_{\min},0)}{1-\gamma},
\frac{\max(r_{\max},0)}{1-\gamma}
\right]
\]
where $r_{\min}$ and $r_{\max}$ are the minimum and maximum rewards in the context, respectively.
Since any discounted return must lie within this range, clipping prevents implausible target values from propagating through subsequent backups.

\subsection{Transferring Action Preferences with Margin Loss}

A straightforward approach to transferring the teacher's knowledge is to minimize the mean squared error (MSE) between the teacher's and student's Q-values across all actions, following the policy distillation approach of Rusu et al. \citep{rusu2016policy}.
The per-state MSE loss is defined as
\[
\mathcal{L}_{\mathrm{MSE}}(s) = \frac{1}{|\mathcal{A}|}\sum_{a\in\mathcal{A}}
\left(Q_\theta(s,a)-Q_T(s,a)\right)^2.
\]
However, the teacher's Q-value estimates may be inaccurate, particularly when the available context is limited.
Direct regression can therefore transfer errors in the teacher's value estimates along with useful action preferences.

Instead, PHI-DQN transfers the teacher's action preferences using the large-margin classification loss introduced in DQfD \citep{hester2018deep}. Let the teacher's greedy action at state $s$ be $a_T(s)=\arg\max_a Q_T(s,a)$. The margin loss encourages the student to assign this action a Q-value that exceeds those of all other actions by a margin $m>0$, without requiring the student to match the teacher's absolute Q-values:
\[
\mathcal{L}_{\mathrm{margin}}(s) = \max_a \left[Q_\theta(s,a)+m1_{a\neq a_T(s)}\right]
- Q_\theta(s,a_T(s)).
\]

The student is trained by combining its standard TD loss with the margin loss:
\[
\mathcal{L}(\theta) = \mathcal{L}_{\mathrm{TD}}(\theta)
+ g\frac{1}{|\mathcal{M}|}\sum_{s\in\mathcal{M}}\mathcal{L}_{\mathrm{margin}}(s),
\]
where $\mathcal{M}$ is a minibatch of states sampled from the replay buffer and $g\in[0,1]$ controls the influence of the teacher. PHI-DQN uses a fixed $g=1$.

In environments with complex value functions, TabPFN can make large Q-value errors.
The resulting action preferences can hinder the student's learning.
We therefore propose an adaptive variant of PHI-DQN, which adjusts $g$ during training.
It starts with the same teacher weight and periodically compares the returns of the greedy student and teacher policies.
When the student earns a higher mean return, we reduce $g$. If the student consistently outperforms the teacher, we set $g=0$ and stop teacher refits.
The student then continues learning with its TD loss.

\section{Experiments}
\label{sec:experiemnt}
\subsection{Experimental Settings}

The main comparison uses CartPole-v1 with the shaped reward of \citet{schiff2026icr}, and Acrobot-v1 and LunarLander-v3 with their original rewards.
The training budgets are 50{,}000 steps for CartPole, 10{,}000 for Acrobot, and 100{,}000 in the planned LunarLander protocol.
Within an environment, PHI-DQN and DQN share the same student settings.
We compare them with ICR-RL, PPO, and TRPO where matched runs are available.
We exclude TabQL from the comparison because its implementation is not publicly available and our independent implementation failed to reproduce the reported performance.

The TabPFN~3.5 teacher uses 10 backups every 500 steps and up to 2{,}000 transitions, split equally between recent high-return episodes and uniform replay.
PHI-DQN uses a margin of 0.8. We evaluate the acting policy on 10 episodes every 1\% of training, using the original environment reward.
PHI-DQN acts with the greedy student at evaluation. We report 10 seeds per completed configuration. AUC is the mean evaluation return across checkpoints for each seed.

For the adaptive variant, we evaluate each greedy policy on five episodes every 5\% of the training budget. We halve $g$ when the student's mean return is strictly higher and set $g=0$ after three consecutive such checks.

\subsection{Learning Performance Across Tasks}
\label{sec:exp-learning}

\begin{figure}[!htbp]
  \centering
  \includegraphics[width=\linewidth]{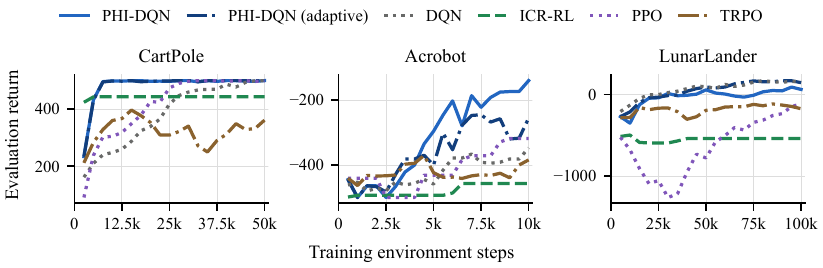}
  \caption{Evaluation return across the main tasks. Each point averages a 5\% training window within each seed and then averages across ten seeds.}
  \label{fig:exp-main}
\end{figure}

We compare PHI-DQN and its adaptive variant with DQN and other available baselines across the three environments. Figure~\ref{fig:exp-main} shows the learning curves, and Table~\ref{tab:exp-main} summarizes AUC.

\paragraph{CartPole.}
On the simpler CartPole task, PHI-DQN reaches the return ceiling early and achieves the highest mean AUC. ICR-RL also learns quickly, but one seed fails to learn, lowering its mean AUC. The adaptive variant tracks PHI-DQN closely and achieves essentially the same mean AUC.

\paragraph{Acrobot.}
Despite the sparse signal from reaching the goal, PHI-DQN substantially improves on DQN and achieves the highest mean AUC. However, fixed-horizon ICR-RL has the lowest mean AUC, consistent with a short backup horizon limiting the propagation of goal information. Adaptive guidance lowers mean AUC relative to PHI-DQN, yet still outperforms every baseline.

\paragraph{LunarLander.}
On the more complex LunarLander task, the TabPFN teacher's estimates can give unreliable action preferences. The teacher's greedy policy performs poorly late in training, and fixed-gate PHI-DQN has lower mean AUC than DQN. Adaptive guidance improves mean AUC over fixed-gate PHI-DQN and brings the student's evaluation return close to DQN's by the end of training.

\begin{table}[!htbp]
  \centering
  \caption{Main comparison. Entries are mean $\pm$ sample standard deviation. Each reported configuration uses ten seeds. Dashes indicate unavailable runs.}
  \label{tab:exp-main}
  \setlength{\tabcolsep}{2pt}
\small
\begin{tabular}{lccc}
\toprule
Method & CartPole & Acrobot & LunarLander \\
\midrule
PHI-DQN & $482.2\pm2.8$ & $-314.2\pm100.3$ & $-28.8\pm43.6$ \\
PHI-DQN (adaptive) & $482.2\pm2.3$ & $-358.2\pm106.0$ & $45.1\pm36.2$ \\
DQN & $381.5\pm17.5$ & $-422.2\pm39.3$ & $63.4\pm36.6$ \\
ICR-RL & $442.3\pm153.8$ & $-478.7\pm46.0$ & $-549.3\pm157.9$ \\
PPO & $414.5\pm13.0$ & $-413.5\pm93.0$ & $-627.1\pm247.2$ \\
TRPO & $322.9\pm63.0$ & $-424.0\pm99.3$ & $-185.8\pm62.2$ \\
\bottomrule
\end{tabular}

\end{table}

\subsection{Controlling Teacher Q-Value Errors}
\label{sec:exp-teacher-errors}

To assess the effects of value clipping and knowledge transfer separately, we compare large-margin loss and MSE regression with and without target clipping (Table~\ref{tab:exp-transfer}).
Across all environments, margin-based transfer achieves higher mean AUC than MSE regardless of clipping, supporting the use of action preferences rather than absolute Q-values.
Clipping further improves or preserves mean AUC across all configurations, with the largest improvement for MSE on LunarLander.
Combining margin loss with clipping achieves the highest mean AUC in every environment.

\begin{table}[!htbp]
  \centering
  \caption{AUC by transfer loss and clipping, as mean $\pm$ sample standard deviation. Margin + clip is PHI-DQN. Each reported configuration uses ten seeds. Dashes indicate unavailable runs.}
  \label{tab:exp-transfer}
  \setlength{\tabcolsep}{2pt}
\small
\begin{tabular}{lccc}
\toprule
Method & CartPole & Acrobot & LunarLander \\
\midrule
Margin + clip & $482.2\pm2.8$ & $-314.2\pm100.3$ & $-28.8\pm43.6$ \\
Margin & $475.1\pm12.0$ & $-323.5\pm95.7$ & $-28.9\pm55.2$ \\
MSE + clip & $373.5\pm37.1$ & $-497.0\pm5.7$ & $-129.7\pm77.7$ \\
MSE & $368.8\pm38.1$ & $-497.0\pm5.7$ & $-252.6\pm204.8$ \\
\bottomrule
\end{tabular}

\end{table}

\section{Conclusion}
\label{sec:conclusion}
We introduced PHI-DQN, which combines in-context FQI with DQN training through progressive horizon extension and action-preference transfer.
Experimental results demonstrate its potential to improve sample efficiency, while also highlighting the limitations of teacher guidance in more complex environments.
Adaptive guidance mitigates these limitations, allowing the student to increasingly rely on its own estimates as training progresses.

\clearpage
\bibliographystyle{plainnat}
\bibliography{references}

\clearpage
\appendix
\section{Full Learning Results}
\label{app:full-results}

\begin{figure}[!htbp]
  \centering
  \includegraphics[width=\linewidth]{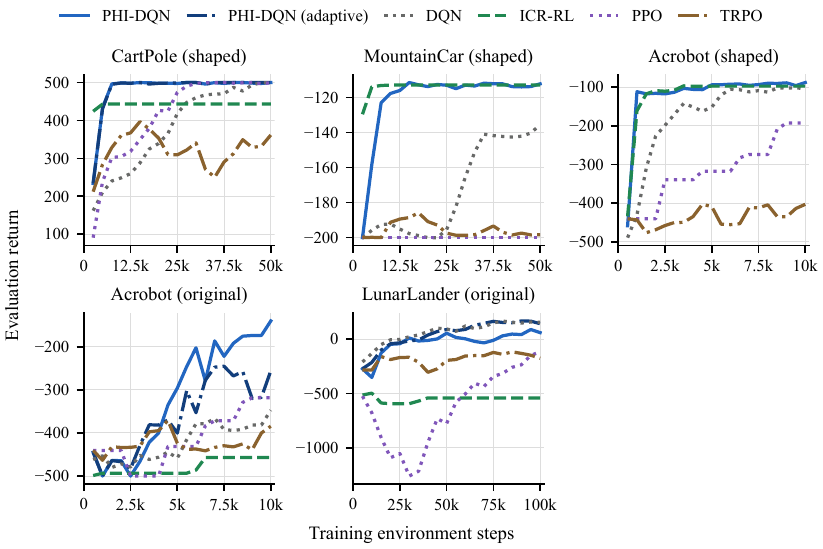}
  \caption{Learning curves across reward settings. Points average evaluation returns in 5\%-wide training windows. Each curve averages ten seeds.}
  \label{fig:app-full-learning}
\end{figure}

We include all five reward--environment settings. For the additional shaped-reward tasks, the training budgets are 50{,}000 steps for MountainCar and 10{,}000 for Acrobot. On shaped-reward MountainCar, ICR-RL improves first and PHI-DQN closes the gap later. On shaped-reward Acrobot, both improve early, while DQN catches up more gradually. On original-reward Acrobot, PHI-DQN has higher mean AUC than ICR-RL, PPO, and TRPO (Figure~\ref{fig:app-full-learning}, Table~\ref{tab:app-full-learning}). On LunarLander, DQN leads in mean AUC, followed by the adaptive variant and fixed-gate PHI-DQN. Over the final 20\% of training, the adaptive variant and DQN reach similar mean returns, while fixed-gate PHI-DQN remains lower. On the shaped-reward tasks, the adaptive gate switches the teacher off in 4 of 10 seeds on MountainCar and 9 of 10 on Acrobot; its mean AUC falls below fixed-gate PHI-DQN but stays above DQN.

\begin{table}[!htbp]
  \centering
  \caption{AUC across reward settings, reported as mean $\pm$ sample standard deviation. Each reported configuration uses ten seeds.}
  \label{tab:app-full-learning}
  \setlength{\tabcolsep}{2pt}
\small
\begin{tabular}{lccccc}
\toprule
Method & CartPole & MountainCar & Acrobot & Acrobot & LunarLander \\
 & shaped & shaped & shaped & original & original \\
\midrule
PHI-DQN & $482.2\pm2.8$ & $-120.5\pm2.3$ & $-118.1\pm11.5$ & $-314.2\pm100.3$ & $-28.8\pm43.6$ \\
PHI-DQN (adaptive) & $482.2\pm2.3$ & $-133.8\pm10.6$ & $-136.1\pm11.2$ & $-358.2\pm106.0$ & $45.1\pm36.2$ \\
DQN & $381.5\pm17.5$ & $-172.6\pm7.9$ & $-175.5\pm13.7$ & $-422.2\pm39.3$ & $63.4\pm36.6$ \\
ICR-RL & $442.3\pm153.8$ & $-113.8\pm6.9$ & $-120.1\pm16.3$ & $-478.7\pm46.0$ & $-549.3\pm157.9$ \\
PPO & $414.5\pm13.0$ & $-200.0\pm0.0$ & $-314.1\pm129.5$ & $-413.5\pm93.0$ & $-627.1\pm247.2$ \\
TRPO & $322.9\pm63.0$ & $-195.5\pm4.2$ & $-435.9\pm91.0$ & $-424.0\pm99.3$ & $-185.8\pm62.2$ \\
\bottomrule
\end{tabular}

\end{table}

\section{Teacher Value Estimates on Original-Reward Acrobot}
\label{app:horizon}

\begin{figure}[!htbp]
  \centering
  \includegraphics[width=0.78\linewidth]{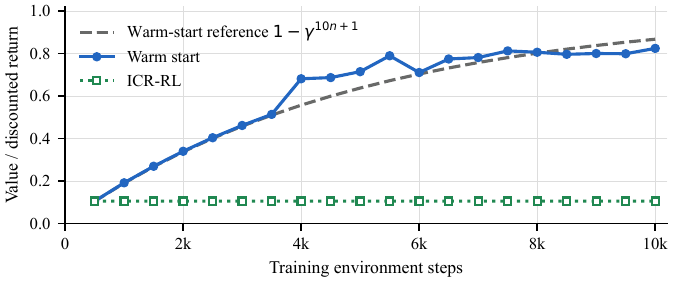}
  \caption{Teacher value estimates relative to the discounted return of the greedy policies of warm-start PHI-DQN and ICR-RL. The gray dashed line is the warm-start reference after $n$ refits, one every 500 environment steps.}
  \label{fig:app-horizon}
\end{figure}

We divide the teacher's initial-state estimate $\max_a Q_T(s_0,a)$ by the discounted return of its greedy policy from the same evaluation start states. Figure~\ref{fig:app-horizon} compares the median across ten seeds at shared environment-step checkpoints. ICR-RL stays near $1-\gamma^{11}\approx0.105$, the reference for one immediate reward and ten backups under a constant reward. With warm starts, the ratio rises to 0.19 at 1,000 steps, 0.46 at 3,000, and 0.82 at 10,000. Its trajectory is consistent with reward information propagating over successive refits. Nine warm-start students reach a mean evaluation return of at least $-100$ at some checkpoint, compared with one seed for DQN and none for ICR-RL.

\section{Full Results for Controlling Teacher Q-Value Errors}
\label{app:transfer}

\begin{figure}[!htbp]
  \centering
  \includegraphics[width=\linewidth]{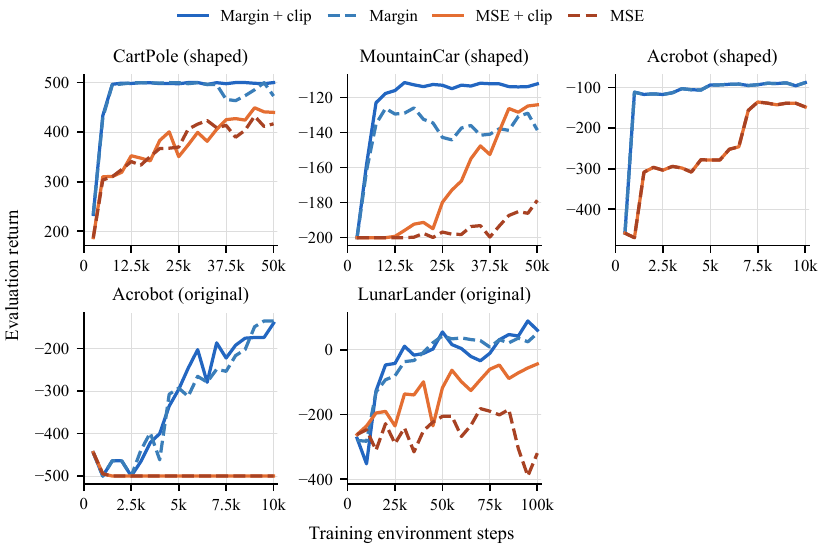}
  \caption{Learning curves for margin loss and MSE with and without clipping. Margin + clip is PHI-DQN. Points average the preceding 5\% of training. Each curve averages ten seeds.}
  \label{fig:app-transfer}
\end{figure}

\begin{figure}[!htbp]
  \centering
  \includegraphics[width=\linewidth]{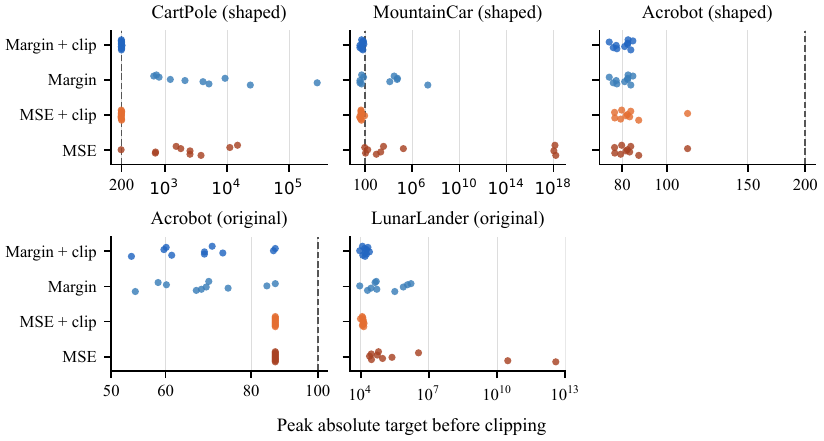}
  \caption{Peak absolute pre-clipping Bellman target per seed. We take the maximum over the final attempted backup of each teacher run. Dashed lines show nominal discounted-return bounds where shown. Axes are logarithmic and ranges vary by environment.}
  \label{fig:app-peaks}
\end{figure}

The largest benefit of clipping appears on shaped-reward MountainCar, where the clipped margin variant sustains higher returns and clipping also helps MSE (Figure~\ref{fig:app-transfer}, Table~\ref{tab:app-transfer}). Without clipping, five of ten margin-loss seeds exceed ten times the nominal bound and three MSE seeds produce targets past the fitting threshold. On shaped-reward Acrobot, the clipping variants overlap within each loss (Figure~\ref{fig:app-peaks}). On original-reward Acrobot, the two MSE variants have identical mean AUC. On LunarLander, clipping improves mean AUC for MSE, with little difference between the margin variants.

\begin{table}[!htbp]
  \centering
  \caption{AUC for all transfer settings, reported as mean $\pm$ sample standard deviation. Each reported configuration uses ten seeds. Dashes indicate unavailable runs.}
  \label{tab:app-transfer}
  \setlength{\tabcolsep}{2pt}
\small
\begin{tabular}{lccccc}
\toprule
Method & CartPole & MountainCar & Acrobot & Acrobot & LunarLander \\
 & shaped & shaped & shaped & original & original \\
\midrule
Margin + clip & $482.2\pm2.8$ & $-120.5\pm2.3$ & $-118.1\pm11.5$ & $-314.2\pm100.3$ & $-28.8\pm43.6$ \\
Margin & $475.1\pm12.0$ & $-139.6\pm22.0$ & $-118.1\pm11.5$ & $-323.5\pm95.7$ & $-28.9\pm55.2$ \\
MSE + clip & $373.5\pm37.1$ & $-169.6\pm11.9$ & $-253.6\pm122.7$ & $-497.0\pm5.7$ & $-129.7\pm77.7$ \\
MSE & $368.8\pm38.1$ & $-195.4\pm6.6$ & $-253.6\pm122.7$ & $-497.0\pm5.7$ & $-252.6\pm204.8$ \\
\bottomrule
\end{tabular}

\end{table}

\end{document}